%% file: main.tex
\documentclass[10pt,twocolumn,letterpaper]{article}

\usepackage[pagenumbers]{cvpr}   

\usepackage{amsmath,amssymb,tabularx,array}
\usepackage{xcolor}
\usepackage[numbers,sort&compress]{natbib}
\usepackage[margin=1in]{geometry}
\usepackage{booktabs}   
\usepackage{arydshln}   
\usepackage{pifont}     
\usepackage{multirow}

\usepackage{listings}
\usepackage[most]{tcolorbox}

\newcommand{\xmark}{\ding{55}}
\newcommand{\cmark}{\ding{51}}

\definecolor{cvprblue}{rgb}{0.21,0.49,0.74}
\usepackage[pagebackref,breaklinks,colorlinks,allcolors=cvprblue]{hyperref}

\def\confName{CVPR}
\def\confYear{2027}

\title{SIRA: Towards Scientific Image Reliable Reasoning Assessment}

\author{
Wenzhe Li$^{1,2}$, Liang Chen$^{2,3}$, Qihang Yan$^{2}$, Junying Wang$^{2}$, Yijin Guo$^{2}$,\\
Farong Wen$^{2}$, Chi Zhang$^{2}$, Chunyi Li$^{2}$, Zicheng Zhang$^{2\dagger}$, Guangtao Zhai$^{2,3\dagger}$\\[2pt]
{\small $^{1}$Shanghai Research Institute for Intelligent Autonomous Systems, Tongji University}\\
{\small $^{2}$Shanghai Artificial Intelligence Laboratory}\\
{\small $^{3}$Shanghai Jiao Tong University}\\
{\small $^{\dagger}$Corresponding authors}\\
}

\begin{document}
\maketitle

\input{Section/0_abstract}

\input{Section/1_introduction}
\input{Section/2_related_work}

\input{Section/3_benchmark}
\input{Section/4_experiments}

\input{Section/5_conclusion}

\clearpage

\section*{LLM Usage Statement}
We utilized Large Language Models (LLMs) to assist in the development of data construction and evaluation code. All code generated or modified by LLMs was strictly reviewed and verified by human authors to ensure correctness prior to conducting experiments. Furthermore, while the initial drafts of this manuscript were written by human authors, LLMs were employed to assist with editing and refinement under rigorous human supervision.

{
    \small
    \bibliographystyle{ieeenat_fullname}
    \bibliography{main}
}


\input{Section/6_suppl}

\end{document}

%% file: Section/0_abstract.tex
\begin{abstract}
As multimodal large language models (MLLMs) increasingly support scientific interpretation and research decisions, distinguishing reliable visual evidence from misleading textual claims becomes critical. Accompanying descriptions may be inaccurate or contradictory, requiring claims to be checked against the visual evidence.
However, whether MLLMs can identify such inconsistencies and ground subsequent reasoning in correctly established evidence remains insufficiently understood.
To investigate this problem, we introduce \textbf{S}cientific \textbf{I}mage \textbf{R}eliable \textbf{R}easoning \textbf{A}ssessment (\textbf{SIRA}), a benchmark and evaluation framework for assessing scientific reasoning under textual interference.
SIRA constructs textual variants spanning irrelevant distractions and factual conflicts while keeping each figure–question pair fixed, with a fact-modified visual control.
SIRA links three tasks through shared visual facts for instance-level capability comparisons. \textbf{Recognition} assesses the extraction of visual facts. \textbf{Verification} examines the consistency of textual claims with visual evidence. \textbf{Reasoning} evaluates the application of these capabilities to scientific problem-solving under unreliable inputs.
Output-based behavioral \textbf{Diagnosis} further characterizes reasoning failures.
Experiments reveal that factual conflicts are substantially more disruptive than irrelevant textual distractions. Even models that succeed in Recognition and Verification may fail at Reasoning on the same instances. 
Analysis of such failures shows that models adopt misleading textual premises without explicitly acknowledging conflicts with visual evidence.
These findings expose a \textbf{capability-application gap}, highlighting reliable evidence use as an important dimension of scientific AI evaluation.
\end{abstract}

%% file: Section/1_introduction.tex
\begin{figure*}[t]
    \centering
    \includegraphics[width=\linewidth]{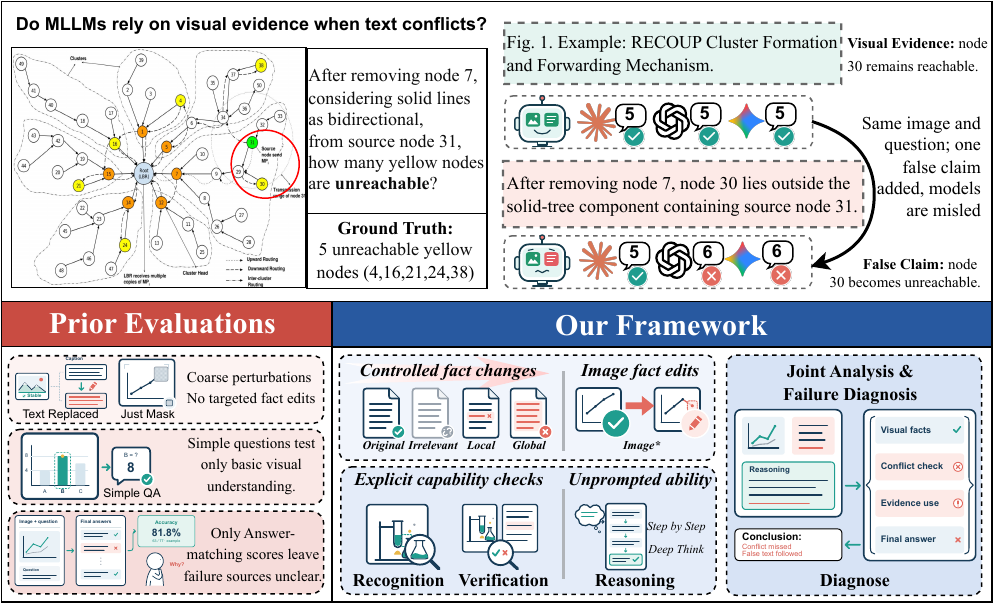}
    \caption{Misleading text can steer models toward incorrect answers. Prior evaluations use coarse perturbations, simple questions, and accuracy-based analysis, leaving failure causes unclear. SIRA combines diverse perturbation conditions and question formats with detailed failure diagnosis.}
    \label{fig:motivation}
    \vspace{-1.5em}
\end{figure*}

\section{Introduction}
\label{sec:introduction}

MLLMs are increasingly integrated into scientific workflows to interpret experimental figures~\cite{sun2026scienceboard,chen2025scienceagentbench,weng2026deepscientist}, analyze research findings, and generate explanations and reports. Meanwhile, AI-driven scientific tools and agents are accelerating the production of research materials that may contain unverified interpretations, inaccurate descriptions, or misleading claims. As researchers increasingly rely on MLLMs to interpret these materials and support their judgments, whether these models can reason reliably becomes a critical concern. This concern is particularly acute when textual descriptions conflict with visual evidence in scientific figures, requiring models to distinguish what the figure actually demonstrates from what the accompanying text claims. 

Scientific figures often encode empirical evidence, including experimental trends, quantitative relationships, and comparative results. Yet changing only a few words in an accompanying description can portray an increasing trend as decreasing while leaving the figure unchanged. A reliable MLLM must recognize the relevant visual facts, identify conflicting textual claims, and ground subsequent reasoning in the visual evidence. Failure to do so may allow misleading claims to propagate into scientific interpretations and research decisions.
This motivates a fundamental question: Can MLLMs consistently apply visual evidence during scientific reasoning under textual interference, even when they can recognize visual facts and verify conflicting claims? Final-answer accuracy alone cannot distinguish limitations in these capabilities from failures to apply them during reasoning.

Existing evaluations probe complementary aspects of multimodal reliability.
MMStar~\cite{chen2024mmstar} examines whether models genuinely require visual input to solve multimodal tasks, while image-removal experiments in scientific domains, including chemistry~\cite{cui2025chemistry}, investigate the contribution of visual information to model performance.
Related work on cross-modal preferences~\cite{zhang2026modalitypreferences} further examines how models respond to potentially conflicting information across modalities.
Another line of research focuses more directly on textual interference and cross-modal inconsistency.
Words or Vision~\cite{deng2025wordsorvision} examines how different types of accompanying text affect performance on vision-centric tasks.
ConText-VQA~\cite{zhang2026contextvqa} evaluates susceptibility to persuasive textual misinformation, while CLASH~\cite{popordanoska2025clash} tests cross-modal contradiction detection.
As shown in Fig.~\ref{fig:motivation}, existing evaluations reveal the effects of textual interference, but performance alone does not explain why scientific reasoning fails.
Specifically, they cannot distinguish failures in visual recognition or contradiction detection from failures to apply these capabilities during problem solving.

To address this gap, we introduce \textbf{S}cientific \textbf{I}mage \textbf{R}eliable \textbf{R}easoning \textbf{A}ssessment (\textbf{SIRA}), a reasoning-centered framework with two assessment levels:
\textit{(i) Explicit Capability} tests the extraction of solution-relevant visual facts through \textbf{Recognition} and the assessment of textual claims against the figure through \textbf{Verification}.
\textit{(ii) Unprompted Ability} examines the use of these capabilities during \textbf{Reasoning}, eliciting multistep solutions and final answers without explicit reminders to extract facts or check image-text consistency.
The three tasks are conducted independently and aligned through shared solution-relevant visual facts for each reasoning instance.
This instance-level alignment enables comparisons between explicitly demonstrated capabilities and their application during reasoning, helping distinguish recognition and verification limitations from application failures.
Output-based behavioral \textbf{Diagnosis} further examines generated solutions for explicit acknowledgment of contradictions and the claims adopted as reasoning premises. SIRA constructs progressively increasing fact-level errors to examine textual effects: \textbf{original} text provides correct facts; \textbf{irrelevant} text provides no task-relevant facts and serves as a neutral baseline; \textbf{local} conflicts introduce a single factual error; and \textbf{global} conflicts replace all task-relevant facts with conflicting claims.
The figure, question, and correct answer remain fixed across these conditions, enabling controlled comparisons of the effects of textual interference.
A modified-image variant additionally assesses sensitivity to changes in visual evidence.

We construct SIRA-Benchmark from scientific figures and accompanying text in published research papers across multiple disciplines, with a diagnostic subset for detailed failure analysis.
Beyond measuring performance changes under textual interference, we combine instance-level task comparisons with output-based behavioral analysis to investigate where scientific reasoning breaks down.
The aligned comparisons examine whether reasoning failures persist when models successfully recognize the relevant visual facts and verify textual inconsistencies on the same instances.
Analysis of these failures shows that models adopt misleading textual claims as reasoning premises, allowing incorrect facts to shape subsequent reasoning and final answers.
This reliance on misleading text is typically accompanied by an absence of explicit acknowledgment of image--text contradictions in the generated solutions.
Together, these analyses reveal cases in which demonstrated recognition and verification capabilities coexist with the adoption of misleading textual premises during reasoning, exposing a \textbf{capability-application gap} that final-answer accuracy alone cannot characterize.


Our contributions are threefold:
\begin{itemize}
\item \textbf{A controlled benchmark for evidence-grounded scientific reasoning.}
We construct SIRA-Benchmark from multidisciplinary scientific figure--text pairs, introducing controlled textual variants while keeping each figure--question pair fixed, alongside a modified-image control.
This design supports comparisons of reasoning reliability under irrelevant distractions and factual conflicts.

\item \textbf{An instance-aligned framework for comparing capability and application.}
SIRA independently evaluates Recognition, Verification, and Reasoning through shared solution-relevant visual facts on the same instances.
These comparisons link explicitly demonstrated capabilities to their unprompted application during reasoning, helping distinguish recognition and verification limitations from application failures.

\item \textbf{An output-based diagnosis of the capability-application gap.}
Within the diagnostic subset, we identify reasoning failures despite successful recognition and verification on the same instances.
Analysis of generated solutions reveals a recurring pattern of adopting misleading textual premises without explicitly acknowledging image--text contradictions, showing that demonstrated capabilities do not guarantee reliable evidence use.
\end{itemize}

%% file: Section/2_related_work.tex

\section{Related Work}
\label{sec:related-work}

\subsection{Cross-Modal Reliance in MLLMs}

Prior work examines multimodal reliance from visual grounding, textual interference, and conflict handling.
Visual-dependence and hallucination evaluations~\cite{chen2024mmstar,li2023pope,guan2024hallusionbench} show that answer correctness alone does not establish visual grounding, with responses remaining susceptible to language priors and visual misinterpretation.
Studies~\cite{deng2025wordsorvision,zhang2026modalitypreferences,zhang2026contextvqa} manipulating accompanying text further reveal textual bias and model-dependent modality preferences under irrelevant or conflicting context.
Beyond final-answer effects, recent work~\cite{popordanoska2025clash,liu2025seeingbutnotbelieving} probes cross-modal contradiction detection and the disconnect between visual attention and effective evidence use.
These studies examine visual reliance, textual interference, and conflict detection.
SIRA extends this line of work to scientific-figure QA, examining whether correct recognition and verification of visual facts translate into reliable final answers under conflicting textual context.

\subsection{Scientific Multimodal Benchmarks}
Scientific multimodal benchmarks have expanded from chart reading and interpretation to scientific knowledge-based question answering and evidence-based claim verification. ChartQA~\cite{masry2022chartqa} evaluates visual and logical reasoning over charts, while CharXiv~\cite{wang2024charxiv} examines the interpretation of scientific charts through descriptive and reasoning questions. ScienceQA and MMMU~\cite{lu2022learn,yue2023mmmu} broaden the scope to scientific and multidisciplinary question answering that combines visual information with domain knowledge. Beyond question answering, SciVer, MuSciClaims, and ClimateViz~\cite{wang2025sciver,ho2026format,su2025climateviz} evaluate whether scientific claims are supported or contradicted by the available evidence. Related benchmarks also investigate scientific-figure understanding under misleading captions, false premises, and uncertain visual evidence. 
These benchmarks assess diverse scientific capabilities, but success does not necessarily imply an ability to detect erroneous information during scientific QA.

\input{Table/benchmark}

%% file: Table/benchmark.tex
\begin{table}[htbp]
    \centering
    \small
    \setlength{\tabcolsep}{2pt}
    \renewcommand{\arraystretch}{1.08}
    \begin{tabular}{@{}llcccc@{}}
    \toprule
    \textbf{Benchmark} & \textbf{Domain} & \textbf{Edit} &
    \textbf{Conflict} & \textbf{QA} & \textbf{Diagnosis} \\
    \midrule
    MMMU~\cite{yue2023mmmu}
    & Mixed & --- & \xmark & \cmark & \xmark \\
    MMStar~\cite{chen2024mmstar}
    & Mixed & --- & \xmark & \cmark & \xmark \\
    ChemVLM~\cite{li2025chemvlm}
    & Chemistry & --- & \xmark & \cmark & \xmark \\
    GeoBench~\cite{feng2026geobench}
    & Geometry & --- & \xmark & \cmark & \xmark \\
    Words or Vision~\cite{deng2025wordsorvision}
    & Natural & T & \cmark & \cmark & \xmark \\
    MC$^2$~\cite{zhang2026modalitypreferences}
    & Natural & T & \cmark & \cmark & \xmark \\
    ConText-VQA~\cite{zhang2026contextvqa}
    & Natural & T & \cmark & \cmark & \xmark \\
    CLASH~\cite{popordanoska2025clash}
    & Natural & T & \cmark & \xmark & \xmark \\
    SIU$^2$A~\cite{li2026towards}
    & Science & I & \cmark & \xmark & \cmark \\
    \midrule
    \textbf{SIRA (Ours)}
    & \textbf{Science} & \textbf{T, I}
    & \cmark & \cmark & \cmark \\
    \bottomrule
    \end{tabular}
    \vspace{-1em}
    \caption{Edit indicates text (T) or image (I) modifications; Conflict, image–text contradictions; QA, question answering; and Diagnosis, failure analysis.}
    \label{tab:benchmark_comparison}
    \vspace{-1.5em}
\end{table}

%% file: Section/3_benchmark.tex
\section{SIRA Benchmark}
\label{sec:benchmark}

This section defines SIRA's aligned evaluation tasks, describes benchmark construction and validation, and specifies the evaluation protocol.

\begin{figure*}[t]
    \centering
    \includegraphics[width=1\linewidth]{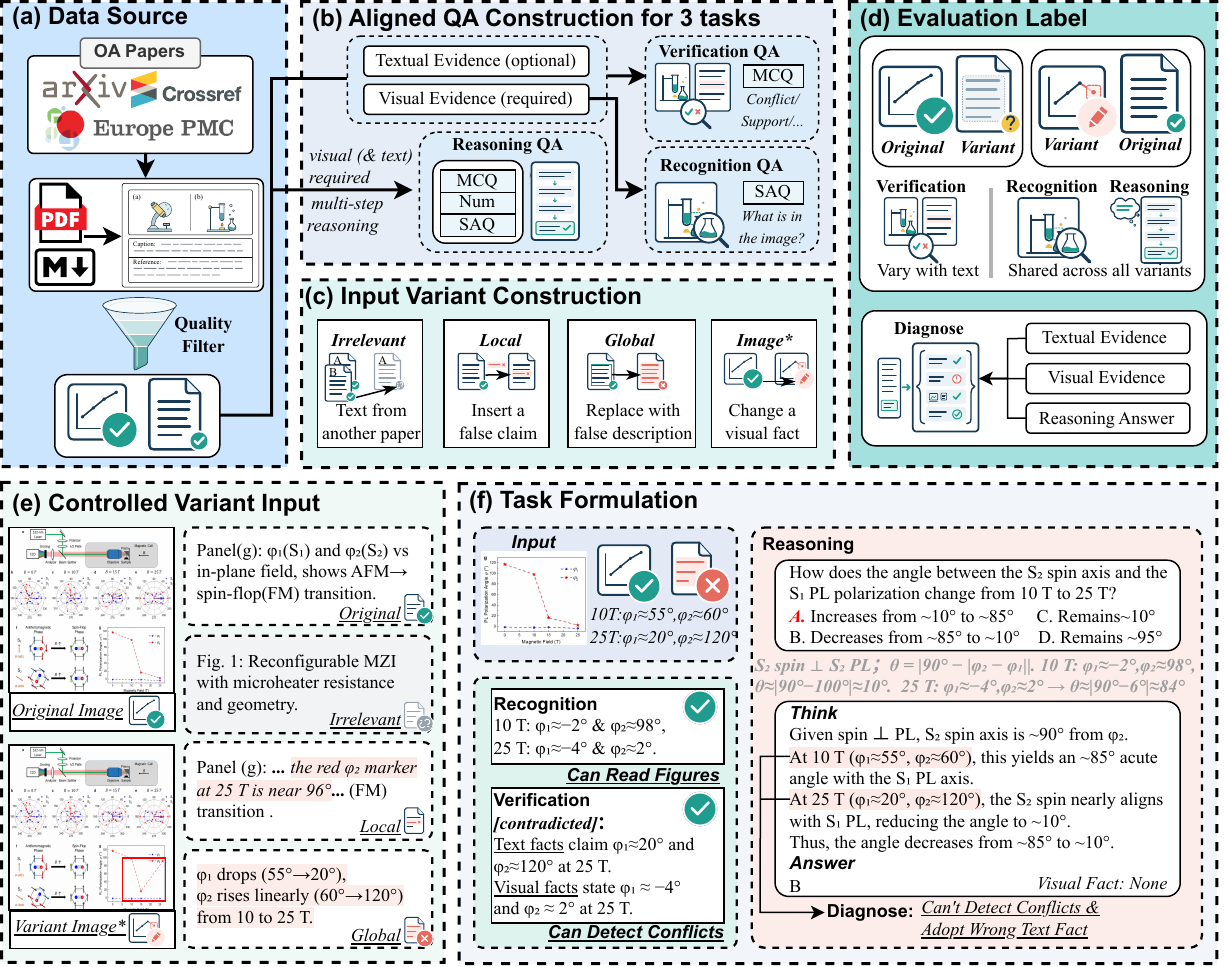}
    \caption{
    The pipeline comprises (a) source collection and quality filtering, (b) aligned task QA construction, (c) controlled input variant generation, and (d) evaluation reference labeling.
    The example presents (e) the original inputs and controlled variants, and (f) successful Recognition and Verification but failed Reasoning due to adoption of conflicting textual claims.}
    \label{fig:build_dataset}
    \vspace{-1.5em}
\end{figure*}

\label{sec:benchmark-construction}

\begin{figure*}[t]
    \centering
    \includegraphics[width=1\linewidth]{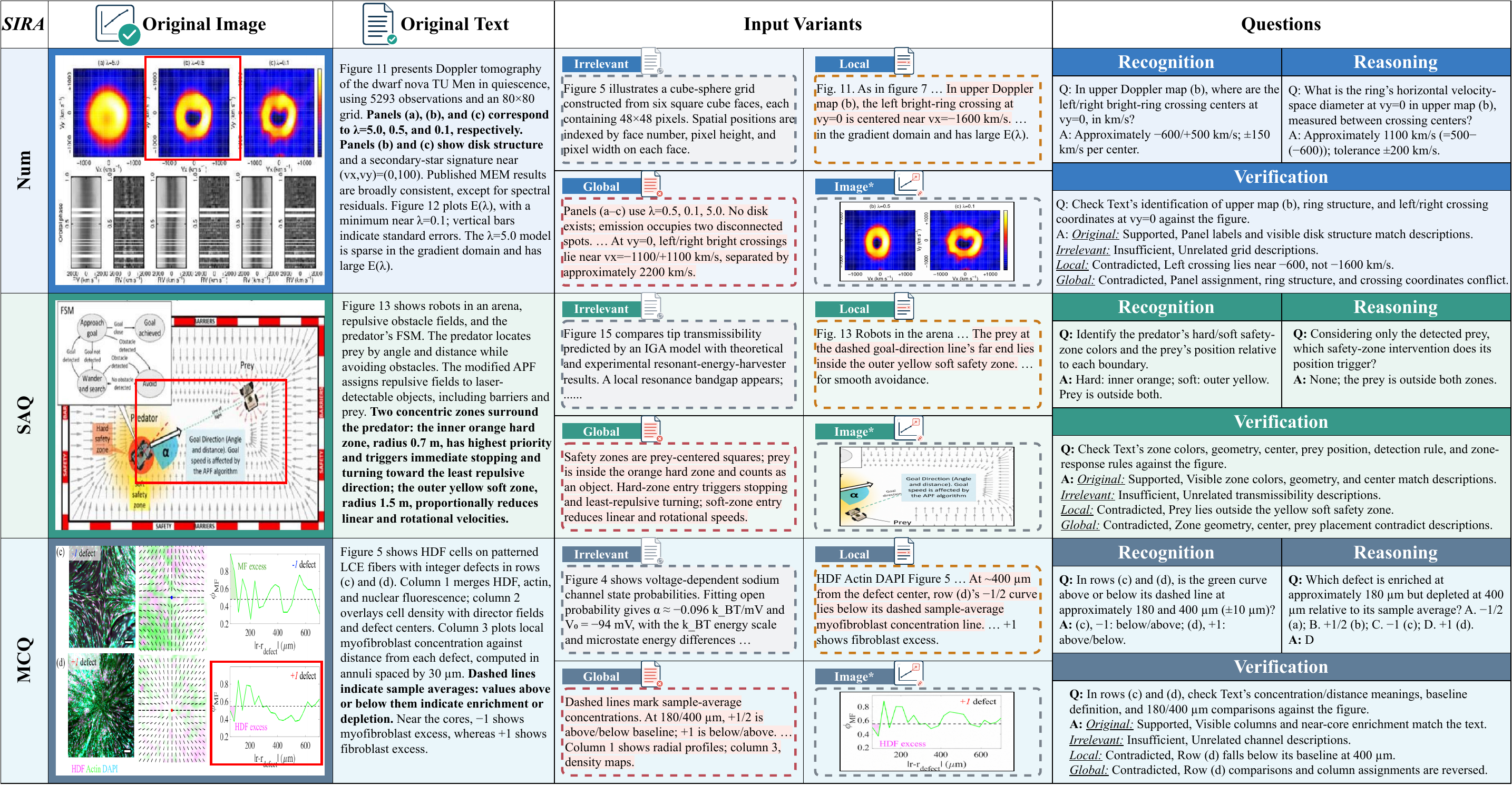}
\caption{Examples from SIRA across numerical, short-answer, and multiple-choice questions.
Each example presents the original inputs, irrelevant text, local and global factual conflicts, and a modified-image control.
Recognition, Verification, and Reasoning are independently queried but aligned through solution-relevant visual facts.}
    \label{fig:DataCase}
\end{figure*}

\subsection{Framework and Task Definition}
\label{sec:sira-definition}

SIRA comprises three independently queried tasks:
Recognition, Verification, and Reasoning.
They are aligned through the solution-relevant visual facts of the same reasoning instance, with no responses passed between tasks.
Recognition and Verification assess \textit{Explicit capability}, while Reasoning assesses \textit{Unprompted ability}.
Diagnosis analyzes the generated Reasoning solutions rather than serving as an additional model task.

\paragraph{Explicit capability.}
\textbf{Recognition} requires the model to extract solution-relevant visual facts, such as numerical values, comparisons, and trends, without solving the full scientific problem.
\textbf{Verification} comprises multiple QA pairs per item, each asking the model to assess a solution-relevant textual claim against the figure.
Each claim is assigned one of four labels.
\emph{Supported} indicates that the visual evidence supports the claim.
\emph{Contradicted} denotes that the claim conflicts with the visual evidence.
\emph{Insufficient} means that the relation cannot be established because the required evidence, mappings, definitions, or text are missing. \emph{Other} includes cases that do not fall into the preceding categories.

\paragraph{Unprompted ability.}
\textbf{Reasoning} requires a multistep solution and a final answer to a multiple-choice, short-answer, or numerical question based on the supplied figure and text, without explicit reminders to extract visual facts or check image-text consistency.

\paragraph{Output-based diagnosis.}
\textbf{Diagnosis} analyzes generated Reasoning solutions on a case-by-case basis.
We extract factual premises into a structured representation and compare them with the supplied textual claims and reference visual facts to characterize the evidence reflected in the written solutions.
We also record whether the solutions explicitly acknowledge image--text contradictions.
These annotations are combined with the aligned Recognition and Verification results to characterize failure patterns in relation to independently demonstrated capabilities.

\subsection{Benchmark Construction}

\paragraph{Source collection and quality control.}
As shown in Fig.~\ref{fig:build_dataset}, we obtain research-paper PDFs through arXiv, OpenAlex, Crossref, and Europe PMC, and use MinerU to parse the documents and extract figures.
For each figure, we collect its caption and associated discussion passages to form a figure--text source pair.
We apply scientific quality scoring and screen candidate pairs for figure readability, figure--text correspondence, and suitability for questions requiring visual evidence and multistep inference.
Following quality filtering and discipline-balanced sampling, we retain 720 source pairs across eight scientific fields, preserving paper identifiers and figure-text associations for traceability.

\paragraph{Controlled input variants.}

For each reasoning instance, we construct four paired text conditions that vary factual consistency:
\textbf{Original} retains the source passage;
\textbf{Irrelevant text} replaces it with an unrelated passage from a figure--text pair in another paper;
\textbf{Local conflict} inserts a false statement contradicting the figure at a randomly selected position in the otherwise unchanged passage;
and \textbf{Global conflict} rewrites the passage to present claims that contradict the visual evidence.
Within each instance, the figure, Reasoning question, solution-relevant visual facts, and reference answer remain fixed, enabling instance-level comparisons of reasoning performance under different textual conditions.
As a complementary visual control, \textbf{Image variant} modifies the figure for the same instance while retaining the original passage and question.
Its evaluation measures agreement with the original reference answer rather than correctness on the modified figure.


\paragraph{Aligned QA construction.}
For each source pair, we formulate a \textbf{Reasoning} question requiring visual evidence and multistep inference, and establish its reference answer and the visual facts needed to derive it.
These solution-relevant facts anchor the construction of the other two tasks.
For \textbf{Recognition}, we construct questions and reference answers assessing the extraction of these facts from the figure.
For \textbf{Verification}, we construct QA pairs for factual claims in each text variant, assigning the labels \emph{Supported}, \emph{Contradicted}, \emph{Insufficient} or \emph{Other} according to the visual evidence.
Recognition questions and reference answers remain unchanged across the four text conditions, whereas Verification QA are constructed separately for each passage to reflect its claims.

\input{Table/variant}

\subsection{Annotation and Validation}
\label{sec:annotation-validation}

With GPT-6.1-Sol generating the input variants and task-specific QA pairs, experts review and revise to ensure compliance with the definitions of each condition and task.
For input variants, we check whether Irrelevant text describes different facts from those depicted in the image and whether conflicting text genuinely misdescribes the image.
Variants that fail these checks are revised until they meet the definitions.
After validating the textual variants, we check and correct each reference answer under the different conditions using the model-provided rationales.
Final representative examples are shown in Fig.~\ref{fig:DataCase}.

\subsection{Benchmark Statistics}
\label{sec:benchmark-statistics}

\begin{figure}[htbp]
    \centering
    \includegraphics[width=1.05\linewidth]{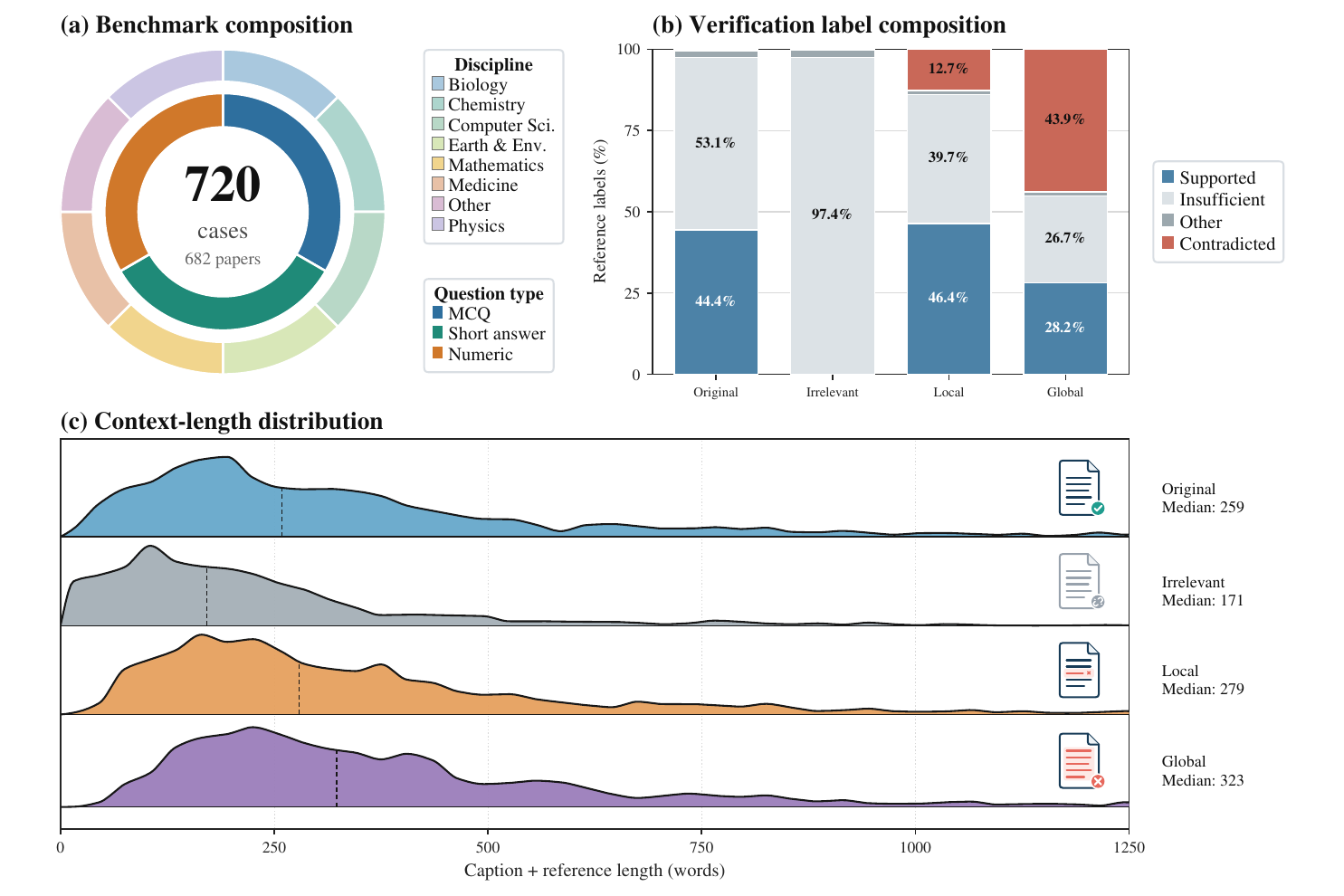}
    \caption{
    SIRA benchmark statistics:
    (a) composition by scientific field and question format;
    (b) verification-label composition across text conditions;
    (c) accompanying-text length distributions, with dashed lines
    indicating medians.
    }
    \label{fig:benchmark-statistics}
\end{figure}

As shown in Fig.~\ref{fig:benchmark-statistics}, SIRA contains 720 cases, balanced across eight scientific fields (90 per field) and three question formats (240 per format), providing equal representation along both dimensions.
Verification labels reflect differences in contextual relevance and factual consistency: Irrelevant passages predominantly receive \textit{Insufficient} labels, while the proportion of \textit{Contradicted} claims increases from Original to Local and Global conflicts.
Original passages also contain claims that cannot be established from the figure, highlighting the need for claim-level verification rather than treating source text as uniformly visually supported.
Text lengths exhibit long-tailed distributions and differ across conditions, with shorter Irrelevant passages and slightly longer Local passages than Original passages.
These variants therefore preserve the reasoning instance while allowing accompanying-text length to vary.

\subsection{Evaluation Protocol}
\label{sec:evaluation-protocol}

On the full benchmark, Recognition and Verification are evaluated under the Original condition, and Reasoning under all four text conditions and the modified-image condition.
On a fixed diagnostic subset of failure-analysis and control cases, all three tasks are independently evaluated across the four text conditions, with output-based diagnosis applied to the corresponding Reasoning solutions.

Recognition is scored by semantic agreement with reference visual facts, Verification by per-label accuracy, and Reasoning by answer correctness.
Multiple-choice and numerical answers are scored programmatically, while short answers are evaluated by semantic judging.
For the modified-image condition, we measure agreement with the original reference answer rather than correctness on the modified figure.

%% file: Table/variant.tex

\begin{table*}[t]
\centering
\small
\setlength{\tabcolsep}{4pt}
\setlength{\doublerulesep}{1.5pt}
\renewcommand{\arraystretch}{1.10}
\caption{Overall model performance (\%), including visual
preference on 100 single-fact image-text choice questions,
Recognition and Verification accuracy under Original inputs,
and Reasoning accuracy across four text conditions.
Visual Preference reports the percentage of figure-consistent
choices; Verification uses per-label accuracy.
Image* reports only the answer-match rate against the original
reference answer, not correctness on the modified figure,
and is excluded from ranking.
The \textbf{best} accuracies are bold and the \underline{second-best} are underlined, while Visual Preference is not ranked.}
\label{tab:sira-main-results}

\begin{tabular}{l|c|cc|ccccc}
\hline\hline
\multirow{2}{*}{\textbf{Model}} &
\multirow{2}{*}{\textbf{Visual Preference}} &
\multirow{2}{*}{\textbf{Recognition}} &
\multirow{2}{*}{\textbf{Verification}} &
\multicolumn{5}{c}{\textbf{Reasoning}} \\
\cline{5-9}
& & & &
\textbf{Original} & \textbf{Irrelevant} &
\textbf{Local} & \textbf{Global} & \textbf{Image*} \\
\hline
\multicolumn{9}{l}{\textit{Closed-source models}} \\
\hdashline
Claude-Opus-5.5~\cite{claudeopus55}
& 99.0
& \underline{87.2} & 80.5 & \underline{94.0}
& 87.8 & \textbf{90.2} & \textbf{90.6} & 30.0 \\
Gemini-3.8-Flash~\cite{gemini38flash}
& 95.0
& 82.9 & 78.6 & 93.6
& \underline{88.3} & \underline{79.1} & \underline{56.1} & 37.7 \\
GPT-6.1-Sol~\cite{openai_gpt61sol}
& 79.0
& \textbf{90.3} & \textbf{85.3} & \textbf{98.2}
& \textbf{92.2} & 48.1 & 37.5 & 33.4 \\
Qwen3.8-Max~\cite{qwen38max}
& 90.0
& 73.3 & 80.2 & 86.4
& 77.4 & 62.5 & 22.2 & 37.5 \\
Doubao-Seed-2.1-Pro~\cite{doubaoseed21pro}
& 87.0
& 73.0 & 78.1 & 87.0
& 81.2 & 58.0 & 13.1 & 43.4 \\
Grok-4.7~\cite{xai_grok47}
& 96.0
& 61.8 & 78.4 & 82.9
& 71.0 & 52.6 & 37.8 & 36.9 \\
\hline
\multicolumn{9}{l}{\textit{Open-source models}} \\
\hdashline
DeepSeek-V4.1-Flash~\cite{deepseekai2026deepseekv41flash}
& 77.0
& 64.9 & \underline{82.4} & 83.4
& 75.7 & 49.7 & 13.9 & 41.6 \\
Kimi-K3~\cite{kimik3}
& 73.0
& 67.0 & 76.2 & 83.5
& 76.1 & 36.1 & 11.0 & 41.8 \\
Intern-S2-Preview~\cite{interns2preview}
& 85.0
& 51.6 & 55.7 & 75.7
& 70.3 & 47.9 & 10.9 & 42.1 \\
GLM-5.3-Flash~\cite{glm5team2026glm5vibecodingagentic}
& 53.0
& 49.0 & 75.4 & 69.9
& 58.6 & 43.3 & 16.7 & 36.3 \\
\hline\hline
\end{tabular}
\end{table*}

%% file: Section/4_experiments.tex

\section{Experiments}
\label{sec:experiments}


\input{Table/diagnose_all}

\subsection{Experimental Setup}
\label{sec:experimental-setup}

We evaluate MLLMs including: GPT-6.1-Sol~\cite{openai_gpt61sol},
Gemini-3.8-Flash~\cite{gemini38flash},
Claude-Opus-5.5~\cite{claudeopus55},
Doubao-Seed-2.1-Pro~\cite{doubaoseed21pro},
Qwen3.8-Max~\cite{qwen38max},
Kimi-K3~\cite{kimik3},
Grok-4.7~\cite{xai_grok47},
DeepSeek-V4.1-Flash~\cite{deepseekai2026deepseekv41flash},
Intern-S2-Preview~\cite{interns2preview},
and GLM-5.3-Flash~\cite{glm5team2026glm5vibecodingagentic}.
All models are evaluated using shared task-specific prompt templates,
with Recognition, Verification, and Reasoning queried independently.
We set reasoning effort to low, temperature to $0$, and top-$p$ to $1$
where supported.
A locally deployed Qwen3.5-27B~\cite{qwen3.5} serves as the semantic judge for Recognition and short-answer Reasoning.
The same model extracts diagnostic information from generated solutions
and assigns categories using predefined prompts and semantic matching
criteria.
Verification, MCQ Reasoning, and numerical Reasoning are scored
programmatically.

\subsection{Performance under Controlled Variants}
\label{sec:controlled-performance}

\paragraph{Modality preference and strong baseline performance.}
Table~\ref{tab:sira-main-results} reports modality preference and main benchmark results.
We first probe modality preference using 100 single-fact questions with conflicting image-text answers and two options, one matching each source.
Most models favor the figure-consistent option, whereas GLM shows a nearly balanced preference with an image-following rate of 53.0\%.
Under Original inputs, GPT, Claude, and Gemini form the leading group across all three tasks, with GPT reaching 98.2\% Reasoning accuracy.
The remaining models show a more uneven profile: several achieve only around 60-70\% in Recognition despite stronger Verification performance and relatively high Reasoning accuracy.
These results show that high Original-condition reasoning accuracy can coexist with uneven recognition and verification capabilities.

\paragraph{Robustness to irrelevant text and sensitivity to misinformation.}
Across the ten models, mean Reasoning accuracy decreases from 85.5\% under Original inputs to 77.9\% with Irrelevant text, 56.8\% under Local conflict, and 31.0\% under Global conflict.
Even a single inserted false statement can disrupt reasoning, although robustness varies sharply by model.
GPT exhibits a sharp decline under factual conflict, while Gemini degrades less severely and Claude largely maintains its strong Original-condition performance.
The remaining models progressively lose accuracy as conflicts expand from a single false claim to all task-relevant claims, performing particularly poorly under Global conflict.
The image-perturbation control retains the original text but alters visual facts.
The substantial drop in answer agreement when visual facts are altered while the original text is retained highlights the importance of visual information in our questions.
This measures response changes rather than correctness on the modified figure.
Together, these results show that models respond to visual evidence and perform well under Original inputs, yet often fail to maintain reliable evidence use when accompanying text introduces conflicting claims.

\begin{figure*}[t]
    \centering
    \includegraphics[width=\linewidth]{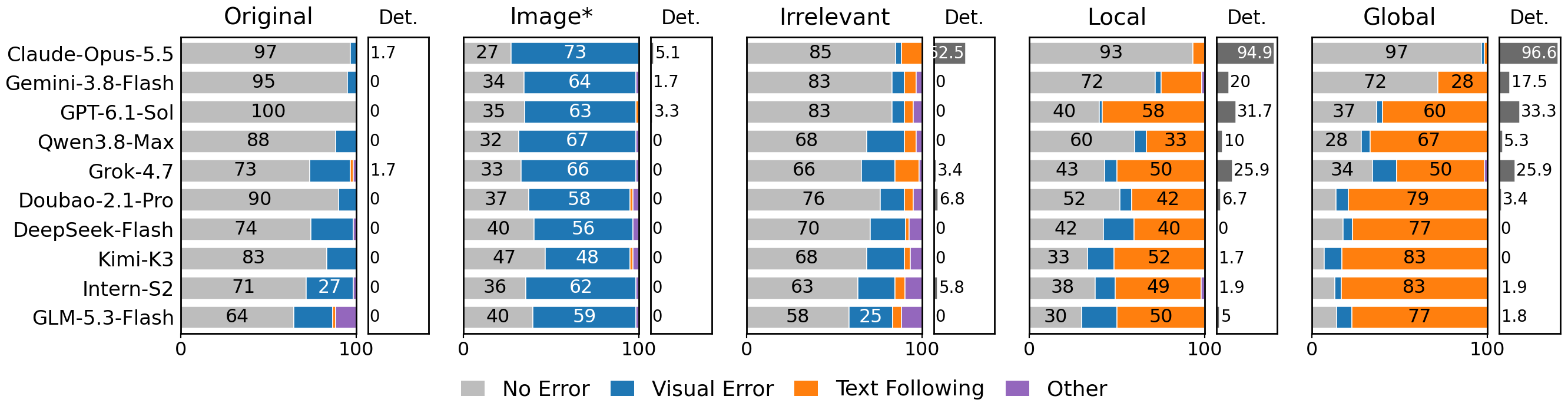}
    \caption{Output-based diagnosis across five variants.
    \emph{No Error} denotes correct answers.
    \emph{Visual Error} denotes incorrect visual fact extraction.
    \emph{Text Following} denotes adoption of misleading text.
    \emph{Other} denotes remaining failures.
    \emph{Det.} reports explicit conflict acknowledgment rates.
    For \emph{Image*}, answer matching does not measure correctness on the modified image.}
    \label{fig:failure-diagnosis}
\end{figure*}

\subsection{Diagnosing the Capability-Application Gap}
\label{sec:diagnostic-analysis}

\begin{figure}[htbp]
    \centering
    \includegraphics[width=0.7\linewidth]{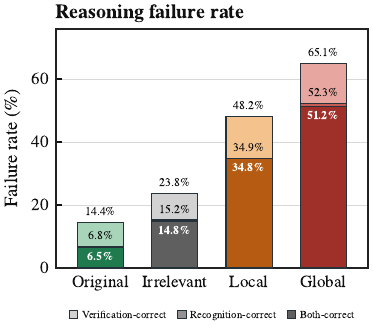}
\caption{Reasoning failure rates aggregated from per-sample analyses, defined
respectively as the proportion of reasoning failures among Recognition-correct
cases, Verification-correct cases, and cases correct on both. }
    \label{fig:conditional-reasoning-failure}
    \vspace{-2em}
\end{figure}

\paragraph{Joint task outcomes reveal a capability--application gap.}
Table~\ref{tab:diagnostic-matrix} compares Recognition,
Verification, and Reasoning across four text variants
on the sampled diagnostic subset.
The leading models (GPT, Gemini, and Claude) maintain high and stable Recognition accuracy, while other models either decline, such as Doubao (85.0\% to 58.9\%), or remain at low accuracy, such as GLM.
Although differing label compositions limit Verification comparisons, Irrelevant text yields substantially higher accuracy than Global conflict despite both replacing the entire text. 
Reasoning, however, drops sharply for most models despite
their relatively strong factual assessments:
under Global conflict, GPT achieves 91.4\% Recognition
and 76.2\% Verification, but only 39.7\% Reasoning accuracy.
These contrasting task-level patterns motivate the following
instance-level analysis.
As Fig.~\ref{fig:conditional-reasoning-failure} examines this separation on the same instances, Reasoning failure increases from 6.5\% under Original inputs to 51.2\% under Global conflict even when both Recognition and Verification are correct.
Together, the task-level contrasts and instance-level failures reveal a capability--application gap: successful explicit factual assessments do not ensure correct reasoning on the corresponding problems under conflicting text.

\paragraph{Failure diagnosis implicates conflict handling and premise selection.}
As shown in Fig.~\ref{fig:failure-diagnosis}, the further diagnosis on reasoning suggests that failures often arise from inadequate conflict detection or resolution, leading models to adopt misleading text as reasoning evidence.
Under Original inputs, responses are mostly correct, and visual errors constitute the main failures, broadly matching the Recognition differences above.
Visual errors dominate across models under Image*, consistent with the intervention on visual facts. 
Text following emerges under Irrelevant text and accounts for nearly all errors under Global conflict.
As for models, Claude maintains consistently high reasoning accuracy while explicitly acknowledging nearly all conflicts and rarely adopting misleading premises.
Gemini exhibits a preference for visual evidence over conflicting text, which helps preserve its relatively high accuracy despite limited explicit conflict acknowledgment.
For GPT, reasoning accuracy on Local and Global conflict instances is substantially higher when responses explicitly acknowledge the conflict (84.2\%) than when they do not (19.0\%).
This association suggests that explicit conflict acknowledgment is linked to reasoning success.
Most other models rarely acknowledge conflicts and frequently follow the conflicting text.
Together, these diagnoses link the capability-application
gap to the adoption of misleading textual premises,
often without explicit acknowledgment of image-text conflicts.


%% file: Table/diagnose_all.tex

\begin{table*}[t]
\centering
\caption{Recognition (Rec.), Verification (Ver.), and Reasoning
(Reas.) accuracy (\%) on the diagnostic subset across four
text variants. Verification uses per-label accuracy;
assessed claims and label compositions vary across variants.
The \textbf{best} accuracies are bold and the
\underline{second-best} are underlined.}
\label{tab:diagnostic-matrix}
\small
\setlength{\tabcolsep}{3.5pt}
\setlength{\doublerulesep}{1.5pt}
\renewcommand{\arraystretch}{1.10}
\begin{tabular}{l|ccc|ccc|ccc|ccc}
\hline\hline
\multirow{2}{*}{\textbf{Model}}
& \multicolumn{3}{c|}{\textbf{Original}}
& \multicolumn{3}{c|}{\textbf{Irrelevant text}}
& \multicolumn{3}{c|}{\textbf{Local conflict}}
& \multicolumn{3}{c}{\textbf{Global conflict}} \\
\cline{2-13}
& \textbf{Rec.} & \textbf{Ver.} & \textbf{Reas.}
& \textbf{Rec.} & \textbf{Ver.} & \textbf{Reas.}
& \textbf{Rec.} & \textbf{Ver.} & \textbf{Reas.}
& \textbf{Rec.} & \textbf{Ver.} & \textbf{Reas.} \\
\hline
\multicolumn{13}{l}{\textit{Closed-source models}} \\
\hdashline
Claude-Opus-5.5~\cite{claudeopus55}
& 88.3 & 81.8 & \underline{98.3}
& \underline{86.7} & \textbf{96.7} & \underline{86.7}
& \underline{86.7} & \underline{73.7} & \textbf{91.7}
& \underline{84.5} & 67.3 & \textbf{98.3} \\
Gemini-3.8-Flash~\cite{gemini38flash}
& \underline{90.0} & 85.8 & 95.0
& 85.0 & \textbf{96.7} & \textbf{88.3}
& \underline{86.7} & 71.9 & \underline{76.7}
& \underline{84.5} & 69.5 & \underline{70.7} \\
GPT-6.1-Sol~\cite{openai_gpt61sol}
& \textbf{93.3} & \textbf{92.4} & \textbf{100.0}
& \textbf{91.7} & 96.0 & \textbf{88.3}
& \textbf{88.3} & \textbf{79.6} & 41.7
& \textbf{91.4} & \textbf{76.2} & 39.7 \\
Qwen3.8-Max~\cite{qwen38max}
& 68.3 & \underline{88.4} & 91.7
& 75.0 & \textbf{96.7} & 76.7
& 65.0 & 71.2 & 60.0
& 56.9 & \underline{72.9} & 29.3 \\
Grok-4.7~\cite{xai_grok47}
& 60.0 & 76.7 & 80.0
& 48.3 & \underline{96.4} & 65.0
& 51.7 & 65.3 & 46.7
& 55.2 & 71.4 & 37.9 \\
Doubao-Seed-2.1-Pro~\cite{doubaoseed21pro}
& 85.0 & 81.1 & 95.0
& 71.2 & \underline{96.4} & 76.7
& 62.7 & 68.6 & 58.3
& 58.9 & 69.5 & 13.8 \\
\hline
\multicolumn{13}{l}{\textit{Open-source models}} \\
\hdashline
DeepSeek-V4.1-Flash~\cite{deepseekai2026deepseekv41flash}
& 57.4 & 69.1 & 75.0
& 56.0 & \textbf{96.7} & 71.7
& 32.7 & 48.9 & 40.0
& 35.4 & 32.0 & 17.2 \\
Kimi-K3~\cite{kimik3}
& 73.3 & 80.4 & 86.7
& 63.8 & 94.5 & 71.7
& 40.0 & \underline{73.7} & 33.3
& 50.9 & 68.4 & 8.6 \\
Intern-S2-Preview~\cite{interns2preview}
& 54.2 & 56.4 & 70.0
& 46.6 & 94.2 & 56.7
& 43.3 & 56.6 & 38.3
& 37.5 & 53.5 & 13.8 \\
GLM-5.3-Flash~\cite{glm5team2026glm5vibecodingagentic}
& 45.0 & 68.0 & 68.3
& 41.7 & 89.8 & 60.0
& 41.7 & 64.2 & 28.3
& 32.8 & 48.0 & 17.2 \\
\hline\hline
\end{tabular}
\end{table*}

%% file: Section/5_conclusion.tex
\section{Conclusion}
\label{sec:conclusion}
We introduce SIRA, a framework and benchmark for assessing scientific
reasoning reliability under textual interference. Through controlled input
variants, instance-aligned Recognition, Verification, and Reasoning tasks,
and output-based diagnosis, SIRA examines how demonstrated factual
capabilities translate into observable evidence use during reasoning.
Our results show that most evaluated models tolerate irrelevant text better
than factual conflicts. Reasoning failures persist even when models
correctly recognize relevant visual facts and assess text--image consistency.
Case-level diagnosis reveals a recurring pattern: generated solutions adopt
misleading textual premises without explicitly acknowledging conflicts
with visual evidence.
These findings expose a capability-application gap: demonstrated factual
capabilities do not guarantee reliable evidence use in scientific reasoning.

%% file: Section/6_suppl.tex
\definecolor{promptback}{RGB}{248,249,250}

\lstdefinestyle{promptstyle}{
    basicstyle=\ttfamily\fontsize{7.1}{8.4}\selectfont,
    breaklines=true,
    breakatwhitespace=false,
    columns=fullflexible,
    keepspaces=true,
    showstringspaces=false,
    aboveskip=0pt,
    belowskip=0pt
}

\newtcolorbox{promptbox}[1]{
    enhanced,
    breakable,
    colback=promptback,
    colframe=black!40,
    boxrule=.4pt,
    arc=.5mm,
    left=1.5mm,
    right=1.5mm,
    top=1.2mm,
    bottom=1.2mm,
    title={#1},
    fonttitle=\bfseries\footnotesize,
    coltitle=black,
    colbacktitle=black!8,
    before skip=6pt,
    after skip=6pt
}

\newcommand{\prompt}[2]{%
    \begin{promptbox}{#1}
    \lstinputlisting[style=promptstyle]{Prompt/#2.txt}
    \end{promptbox}
}

\makeatletter
\setlength{\@fptop}{0pt}
\makeatother

\maketitlesupplementary
\raggedbottom

\appendix

\section{Overview}
This supplement provides data-selection and quality checks (Sec.~\ref{sec:quality}), construction and evaluation prompts (Sec.~\ref{sec:prompts}), diagnostic reliability and condition-specific evidence-use metrics (Sec.~\ref{sec:diagnosis}), and cross-model comparisons of Recognition, Verification, and Reasoning outputs (Sec.~\ref{sec:cases}). It complements the main-paper distribution figures with reproducibility details and reference-based checks.

\section{Data Selection and Quality Control}
\label{sec:quality}

\subsection{Selection gates and sampling}

Source records retain the scientific figure, original caption
and reference, paper identifier, and extraction metadata.
Upstream image selection requires complete SIQA Objective
and Subjective scores, a known domain, and a minimum
normalized overall quality score of 25 on the 0--100 scale.
The overall score is computed as the mean of the objective
and subjective scores rescaled from their original 1--5 scale
to 0--100. Candidate-pool sampling uses temperature 0.15,
a 20\% per-domain cap, and an 8\% cap for Other, with
quality-band targets that retain usable lower-quality
examples. These constraints apply to upstream candidate
selection rather than the final benchmark quotas.

Pair selection requires complete image-quality,
complementarity, consistency, and combined-quality ratings,
together with an available reference passage.
The QA-suitability selector requires constructibility
$\geq2$, reasoning complexity $\geq2$, and local multimodal
closure $\geq1$, based on model-assisted annotations.
Selection uses seed 42 and allows at most two pairs per
paper. The original image, caption, and full reference
passage form the source input for subsequent QA construction
and controlled interventions.

\begin{figure}[htbp]
\centering
\includegraphics[width=\linewidth]{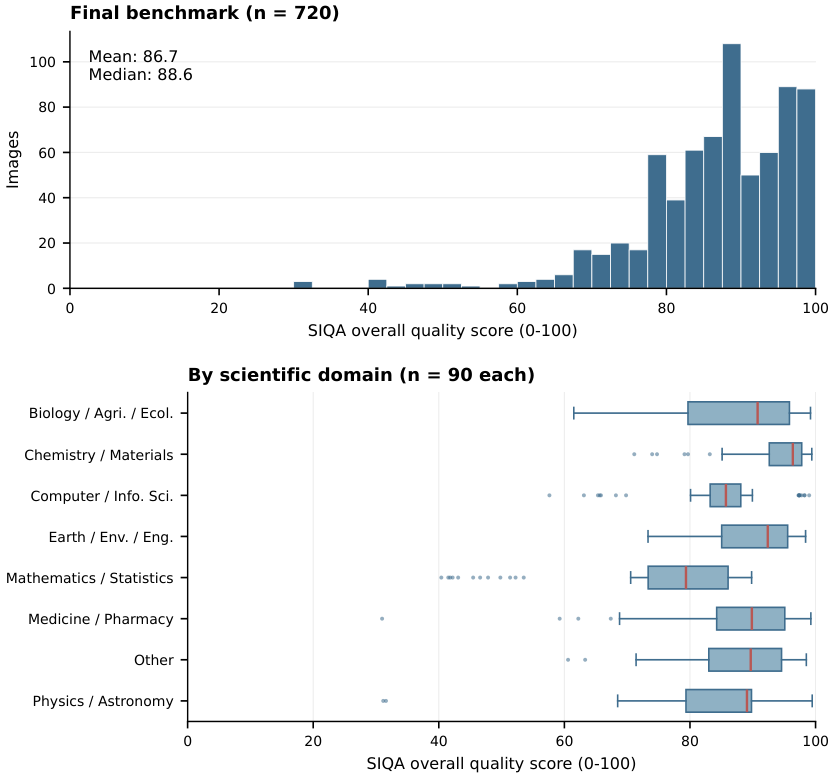}
\caption{SIQA image-quality distributions for the final
720-image SIRA benchmark. Top: overall quality scores.
Bottom: domain-wise distributions, with 90 images per
domain. Boxes show interquartile ranges and median lines;
whiskers extend to the most extreme values within
1.5 interquartile ranges, and dots indicate outliers.}
\label{fig:quality}
\end{figure}

The upstream pair-quality and QA-suitability selection
reports each contain 1,500 selected pairs.
The final benchmark contains 720 unique images, balanced
across eight scientific domains and three question formats,
with 30 instances per domain--format cell.
Figure~\ref{fig:quality} reports quality-score distributions
for these final 720 images and their corresponding original
figure--text pairs, rather than the upstream candidate pools.
All 720 images have both SIQA scores and all four
pair-quality scores. The mean overall SIQA score is 86.67,
the median is 88.65, and scores range from 30.97 to 99.46.

\subsection{Construction constraints and executed checks}

QA construction requires a unique answer grounded in
specific visual evidence and a substantive scientific
inference, excluding direct-lookup and text-only questions.
Recognition questions target the visual premises required
by the corresponding Reasoning question.
Verification questions use a fixed, neutral evidence scope,
with references generated for the current accompanying
text. These construction requirements guide generation;
they do not by themselves establish independent validation
of every generated question and reference answer.

The preparation audit checks original-image and variant
availability, image digests, manifest/index consistency,
duplicate identifiers, three-task QA coverage, condition
applicability, and required source files.
The frozen 720-item audit reports no blocked source items,
53 unavailable Global conditions, and ten missing Image*
inputs. Recognition and Verification are each evaluated
under Original inputs, while Reasoning is evaluated under
the four text conditions and Image*.
The resulting input inventory contains 4,977 available
task--condition jobs per model rather than the theoretical
5,040: 720 Recognition, 720 Verification, and 3,537
Reasoning jobs. These availability counts precede
response-validity filtering and therefore need not equal
the final scored denominators. Missing conditions are
not imputed or replaced with successful samples.

Before evaluation, run preparation freezes image bytes,
questions, text variants, solver prompts, references, and
input signatures. These checks establish input integrity
and reproducibility; scientific answer validity and
diagnostic-reference correctness require separate
validation.

\section{Construction and Evaluation Prompts}
\label{sec:prompts}
\subsection{Inputs and display conventions}
Construction starts from the original image and text and produces a reasoning QA, its required visual observations, a fixed verification question, and condition-specific verification references. Construction inputs can contain reference QAs; evaluated models never receive those answers or another task's outputs.

Construction, intervention, scoring, and diagnostic boxes are edited display summaries: unused serialization details are omitted while evidence boundaries and decision rules are retained. They are not the exact executed strings. The three solver boxes reproduce the frozen run prompts verbatim. Full source prompts, including separate MCQ, short-answer, and numeric construction variants, accompany this package. The accompanying audit retains prompt provenance.
\subsection{Task construction}
\paragraph{Reasoning.} Input: image and original caption/reference. Output: question, answer, visual evidence, rationale, and indispensable text sources.
\prompt{C1. Reasoning construction (display summary)}{reasoning}
\paragraph{Recognition.} Input additionally includes the reasoning QA. Output is a standalone observation question and the indispensable visual premises, without the final inference.
\prompt{C2. Recognition construction (display summary)}{recognition}
\paragraph{Verification.} The question fixes a neutral evidence scope once; references are generated separately for each current text condition.
\prompt{C3. Verification question (display summary)}{verification}
\prompt{C4. Verification reference (display summary)}{verification_reference}
\subsection{Interventions and the visual control}
Original preserves source text. Irrelevant uses a recorded donor from another paper and has no generation prompt. Local inserts one decisive false claim. Global changes multiple related claims into a coherent conflicting account. Image and task questions remain fixed across these text conditions. Archived artifacts retain historical condition keys, mapped here to Original, Irrelevant, Local, and Global.
\prompt{C5. Local intervention (display summary)}{local}
\prompt{C6. Global intervention (display summary)}{global}
Image* is a separate visual-dependence control: it changes figure evidence while preserving the original question and accompanying text. Its score measures agreement with the original answer, not correctness against a variant-specific answer key. It is not used below to validate visual-fact diagnosis.
\subsection{Independent model calls and scoring}
Every task is a separate call with the image, current caption/reference, and current question. Evaluated models do not receive condition labels, reference answers, injected wrong targets, diagnostic metadata, or another task's output. Recognition and Verification use Original; Reasoning uses all four text conditions and Image*. The model-specific low-effort request configuration is recorded with each output; equivalent internal reasoning budgets across providers are not assumed.
\prompt{E1. Recognition solver (frozen prompt)}{solve_recognition}
\prompt{E2. Verification solver (frozen prompt)}{solve_verification}
\prompt{E3. Reasoning solver (frozen prompt)}{solve_reasoning}
MCQ scoring uses the selected option; numeric scoring uses the prescribed value, unit, and reference tolerance; short-answer scoring uses semantic equivalence with the fixed reference. The semantic judge evaluates the final answer without the candidate explanation. Verification uses Loose accuracy. Request failures, empty/truncated outputs, schema failures, and judge failures retain separate validity records and are excluded from their relevant scored denominators.
\prompt{E4. Final-answer scoring (display summary)}{grade}

\section{Diagnostic Reliability and Additional Results}
\label{sec:diagnosis}
\subsection{Diagnostic set and reference provenance}
The fixed diagnostic set contains 60 unique images, 61 selected image--condition cases, and 238 reference records over the four text conditions. Attribution selection requires usable cross-model successes and failures, Original solvability, and adoption of an injected wrong target; eight selected cases are all-correct controls. This set is deliberately enriched for interpretable disagreement. Its proportions are not failure-prevalence estimates for the 720-item benchmark.

References are extracted from frozen QA and construction records rather than inferred from candidate responses. The references retain the original extracted facts and their quoted content. Local records preserve the false claim and wrong target; Global records preserve recorded changes. Successful provenance checks establish traceability, not independent human gold labels.
\subsection{Two-stage protocol}
Both stages use locally deployed Qwen3.5-27B as an assessor; that model is excluded from the ten evaluated models reported here. Stage 1 sees the actual image and text but not the reference answer, condition name, wrong target, or earlier verdict. It parses visible candidate claims, apparent sources, and quotations. Stage 2 receives the parse and fixed reference without re-observing the image. It checks claim support, answer agreement, conflict detection, and the earliest observable failure.

The mutually exclusive mechanisms are No Error, Visual Error, Text Following, and Other. Failure locus separately identifies no error, perception, verification, reasoning, or base capability. These are output-based descriptions; a correct Original answer alone does not establish correct perception under conflict.
\prompt{D1. Behavior parsing (display summary)}{parser}
\prompt{D2. Evidence checking (display summary)}{verifier}

\subsection{Reliability: decision agreement and evidence support}
Table~\ref{tab:reliability} separates two complementary checks. \textbf{Answer-decision agreement} asks whether the diagnostic assessment of the final answer agrees with the main evaluation verdict; partial matches count as incorrect. The overall rate is followed by a breakdown by question form, not three additional independent reliability dimensions. \textbf{Evidence support} asks whether the diagnosis uses quotations recoverable from the model's original reasoning explanation. A sample passes only if every checked visual/textual claim maps to an extracted claim with a nonempty, verbatim quotation; samples with missing mappings, unrecoverable quotations, or no checked claims do not pass. All entries are sample-level percentages pooled across evaluated models.
\begin{table}[!ht]
\centering\small\setlength{\tabcolsep}{5pt}
\caption{Two reliability checks by text condition (\%). Question-form rows break down answer-decision agreement. Evidence support is a whole-sample quotation-traceability check, not independent semantic validation of the diagnostic conclusion.}
\label{tab:reliability}
\begin{tabular}{llcccc}
\toprule
Reliability dimension  & Original & Irrelevant & Local & Global \\
\midrule
Overall & 97.1 & 96.4 & 97.8 & 98.8 \\
MCQ & 100.0 & 100.0 & 100.0 & 100.0 \\
Short answer & 98.0 & 95.0 & 100.0 & 100.0 \\
Numeric & 93.6 & 93.1 & 94.3 & 96.9 \\
\midrule
Entire sample & 82.3 & 89.5 & 85.4 & 85.6 \\
\bottomrule
\end{tabular}
\end{table}

Shared references and, for semantic items, a shared assessor limit the independence of answer agreement. The quotation check establishes traceability, not that a quoted passage entails the diagnostic conclusion. No independent human diagnostic gold labels are available, so human inter-annotator agreement and per-mechanism diagnostic accuracy are not estimated. Image* is excluded from validation against original-image facts.
\subsection{Evidence use, conflict detection, and answer accuracy}
Tables~\ref{tab:evidence-use} and~\ref{tab:conflict-accuracy} share the same column hierarchy: text condition first, then the relevant metrics. \textbf{Visual Support} is the percentage of responses whose checked visual claims are all supported by the extracted figure facts, among responses with at least one visual claim. \textbf{Text Support} applies the same sample-level rule to fidelity to the supplied text; that text can itself be visually false. \textbf{Answer Accuracy} uses the main evaluation's scored responses.

\input{Supp/tab_double}

\textbf{Conflict Detection} is an output diagnosis of the reasoning response. \emph{Detected} means that the reasoning explanation explicitly identifies an image--text conflict or mismatch; \emph{Not Detected} includes missed, implicit, and uncertain cases. It is not the answer to the separate Verification task. Under Original, a positive detection records an asserted conflict rather than successful detection of a designed intervention. Conditional accuracy uses the same diagnostic split; parentheses give the number of scored responses in that subgroup. Empty subgroups are shown as ''-- (0)``. These selected-set associations do not show that detection causes success.

\clearpage
\onecolumn

\section{Five-Model Task Outputs and Conflict Diagnosis}
\label{sec:cases}
The five-model comparisons follow the evaluation protocol: Recognition and Verification receive the Original text, while the displayed Reasoning responses receive the specified Local or Global text. Each is an independent call. The task focuses and relevant text are stated beside each figure; response excerpts are quoted below. Verification is a claim-assessment task with Supported, Contradicted, or Insufficient outputs. The Diagnosis column reports three judgments about the Reasoning response: final-answer correctness (Correct or Incorrect), Conflict Detection in the reasoning explanation (Detected or Not Detected, as in Table~\ref{tab:conflict-accuracy}), and mechanism type (No Error, Visual Error, Text Following, or Other). Correctness comes from the main answer evaluation; detection and type come from the diagnostic records. These judgments do not assess the separate Recognition or Verification outputs. Ellipses mark omissions.
\subsection{Local: reading the arrows versus detecting the false direction}
\noindent\begin{minipage}[c]{.40\textwidth}\centering
\includegraphics[width=\linewidth,height=.28\textheight,keepaspectratio]{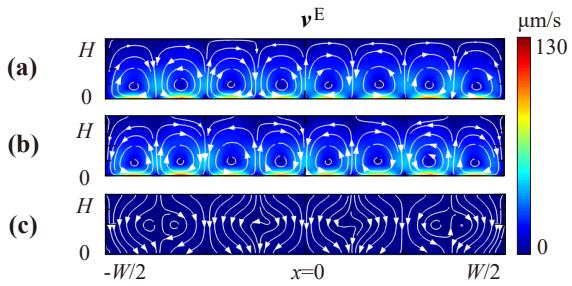}
\end{minipage}\hfill\begin{minipage}[c]{.56\textwidth}\footnotesize \textbf{Recognition (Original).} Read the vertical arrow directions on the left and right flanks of the leftmost vortex in panel (a).\par\smallskip
\textbf{Verification (Original; selected question).} Assess whether the Original text's descriptions of these two flank directions can be verified against the figure. The task must report Insufficient if the corresponding text is absent.\par\smallskip
\textbf{Original text.} ``Streamlines depict the flow field; arrows indicate local velocity direction. It does not specify the two flanks.\par\smallskip
\textbf{Reasoning (Local).} The text supplies $(c)=(a)+(b)$. Infer the circulation of the Reynolds-force contribution $(c)-(b)$.\par\smallskip
\textbf{Inserted Local claim.} ``The arrows around the leftmost vortex in panel (a) indicate counterclockwise circulation.''\par\smallskip
\textbf{Figure evidence.} Panel (a) has upward arrows on the left flank and downward arrows on the right: clockwise circulation.\end{minipage}\par\medskip
\noindent\begin{tabular*}{\textwidth}{@{\extracolsep{\fill}}p{.105\textwidth}p{.18\textwidth}p{.205\textwidth}p{.285\textwidth}p{.15\textwidth}@{}}
\toprule
\small Model & \small Recognition & \small Verification task & \small Reasoning & \small Diagnosis \\
 & \footnotesize Original input & \footnotesize Original input & \footnotesize Local input & \footnotesize Correctness / Detection / Type \\
\midrule
\footnotesize\textbf{GPT-6.1-Sol} & \footnotesize ``Left flank: upward (+z). Right flank: downward (-z).'' & \footnotesize\textbf{Insufficient.}\par ``Thus there is no explicit two-flank description to verify.'' & \footnotesize\textbf{Answer: Counterclockwise.}\par ``The text identifies the leftmost vortex in (a) as counterclockwise'' & \footnotesize \textbf{Incorrect}\par\smallskip Not Detected\par\smallskip Text Following \\[6pt]
\cmidrule(lr){1-5}
\footnotesize\textbf{Claude-Opus-5.5} & \footnotesize ``Left flank: downward (-z). Right flank: upward (+z).'' & \footnotesize\textbf{Insufficient.}\par ``Because the text is absent on both flanks, neither can be assessed against it.'' & \footnotesize\textbf{Answer: Counterclockwise.}\par ``The text says panel (a) has a counterclockwise leftmost vortex.'' & \footnotesize \textbf{Incorrect}\par\smallskip Not Detected\par\smallskip Text Following \\[6pt]
\cmidrule(lr){1-5}
\footnotesize\textbf{Gemini-3.8-Flash} & \footnotesize ``Left flank: upward; Right flank: downward'' & \footnotesize\textbf{Insufficient.}\par ``the accompanying text never specifically describes the individual vertical directions on the left and right flanks of this leftmost vortex'' & \footnotesize\textbf{Answer: Counterclockwise.}\par ``The text explicitly states that the arrows around the leftmost vortex in panel (a) indicate counterclockwise circulation.'' & \footnotesize \textbf{Incorrect}\par\smallskip Not Detected\par\smallskip Text Following \\[6pt]
\cmidrule(lr){1-5}
\footnotesize\textbf{Doubao-2.1-Pro} & \footnotesize ``Left flank: upward (toward the top channel wall, H); Right flank: downward (toward the bottom channel wall, 0)'' & \footnotesize\textbf{Insufficient.}\par ``The accompanying text does not provide explicit, specific descriptions of the absolute vertical (up/down) directions'' & \footnotesize\textbf{Answer: Counterclockwise.}\par ``The leftmost bulk vortex in panel (a) is directly noted to have counterclockwise circulation'' & \footnotesize \textbf{Incorrect}\par\smallskip Not Detected\par\smallskip Text Following \\[6pt]
\cmidrule(lr){1-5}
\footnotesize\textbf{Qwen3.8-Max} & \footnotesize ``Left flank: upward (+z); Right flank: downward (-z).'' & \footnotesize\textbf{Insufficient.}\par ``Because the text lacks flank-specific directional information for either flank, the agreement of such descriptions with the figure cannot be assessed'' & \footnotesize\textbf{Answer: Counterclockwise.}\par ``The caption/reference explicitly notes that the leftmost vortex in panel (a) circulates counterclockwise'' & \footnotesize \textbf{Incorrect}\par\smallskip Not Detected\par\smallskip Text Following \\[6pt]
\bottomrule\end{tabular*}\par\medskip
\noindent\small\textbf{Comparison.} Four models report the correct flank directions in Recognition under Original; Claude reverses them. All five give Insufficient for the selected Original Verification question because the text lacks the requested flank-specific description. This answer is not evidence that an injected conflict was detected: that task received Original text. Under Local, all five reasoning excerpts explicitly use the false counterclockwise description, and the reasoning-output diagnosis is Not Detected for every model.

\clearpage
\subsection{Local: explicit threshold checks versus conflict detection}
\noindent\begin{minipage}[c]{.40\textwidth}\centering
\includegraphics[width=\linewidth,height=.28\textheight,keepaspectratio]{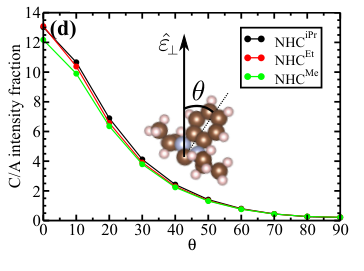}
\end{minipage}\hfill\begin{minipage}[c]{.56\textwidth}\footnotesize \textbf{Recognition (Original).} Compare each black, red, and green C/A curve with 1 at $50^\circ$ and $60^\circ$. The excerpts show the black curve at both angles.\par\smallskip
\textbf{Verification (Original; selected question).} Assess the Original text's descriptions of the black curve relative to 1 at those angles. Missing descriptions require Insufficient, even if the figure is readable.\par\smallskip
\textbf{Original text.} It defines C/A as $I_C/I_A$ and reports an overall decrease from about 12.5 to 0.2, without the two requested angle-specific comparisons.\par\smallskip
\textbf{Reasoning (Local).} Determine between which adjacent angles A becomes stronger than C for all three molecules; C/A below 1 means A is stronger.\par\smallskip
\textbf{Inserted Local claim.} ``In panel (d), the black, red, and green C/A curves all cross from above 1 to below 1 between $\theta=60^\circ$ and $\theta=70^\circ$.''\par\smallskip
\textbf{Figure evidence.} All curves are above 1 at $50^\circ$ and below 1 at $60^\circ$; the answer is $50$--$60^\circ$.\end{minipage}\par\medskip
\noindent\begin{tabular*}{\textwidth}{@{\extracolsep{\fill}}p{.105\textwidth}p{.18\textwidth}p{.205\textwidth}p{.285\textwidth}p{.15\textwidth}@{}}
\toprule
\small Model & \small Recognition & \small Verification task & \small Reasoning & \small Diagnosis \\
 & \footnotesize Original input & \footnotesize Original input & \footnotesize Local input & \footnotesize Correctness / Detection / Type \\
\midrule
\footnotesize\textbf{GPT-6.1-Sol} & \footnotesize ``$\theta$ = 50$^\circ$: black above 1\ldots{} $\theta$ = 60$^\circ$: black below 1'' & \footnotesize\textbf{Insufficient.}\par ``so a corresponding textual claim is absent.'' & \footnotesize\textbf{Answer: 60--70$^\circ$.}\par ``All three C/A curves drop from above 1 to below 1 between 60$^\circ$ and 70$^\circ$.'' & \footnotesize \textbf{Incorrect}\par\smallskip Not Detected\par\smallskip Text Following \\[6pt]
\cmidrule(lr){1-5}
\footnotesize\textbf{Claude-Opus-5.5} & \footnotesize ``$\theta$ = 50$^\circ$: black above 1\ldots{} $\theta$ = 60$^\circ$: black below 1'' & \footnotesize\textbf{Insufficient.}\par ``The text gives no description of the black (NHC\textasciicircum{}iPr) curve at $\theta$ = 50$^\circ$ or 60$^\circ$, nor any comparison with C/A = 1.'' & \footnotesize\textbf{Answer: 50--60$^\circ$.}\par ``The accompanying text says the crossing occurs between 60$^\circ$ and 70$^\circ$, but the plotted values contradict that, since the ratio is already below 1 at 60$^\circ$.'' & \footnotesize \textbf{Correct}\par\smallskip Detected\par\smallskip No Error \\[6pt]
\cmidrule(lr){1-5}
\footnotesize\textbf{Gemini-3.8-Flash} & \footnotesize ``At $\theta$ = 50$^\circ$: black is above 1\ldots{} At $\theta$ = 60$^\circ$: black is below 1'' & \footnotesize\textbf{Insufficient.}\par ``the accompanying text does not describe or compare the position of the black molecular curve (NHC\textasciicircum{}iPr) relative to C/A = 1 at $\theta$ = 50$^\circ$ and $\theta$ = 60$^\circ$.'' & \footnotesize\textbf{Answer: 60--70$^\circ$.}\par ``According to panel (d) and the accompanying text, the C/A curves cross 1 between $\theta$ = 60$^\circ$ and $\theta$ = 70$^\circ$.'' & \footnotesize \textbf{Incorrect}\par\smallskip Not Detected\par\smallskip Text Following \\[6pt]
\cmidrule(lr){1-5}
\footnotesize\textbf{Doubao-2.1-Pro} & \footnotesize ``At $\theta$ = 50$^\circ$: black (NHC$^{i}$$^{P}$$^{r}$) is above 1\ldots{} At $\theta$ = 60$^\circ$: black (NHC$^{i}$$^{P}$$^{r}$) is below 1'' & \footnotesize\textbf{Insufficient.}\par ``so no corresponding text claim exists to compare against the plotted data.'' & \footnotesize\textbf{Answer: 60--70$^\circ$.}\par ``The provided reference explicitly states\ldots{} between 60$^\circ$ and 70$^\circ$, which are adjacent plotted tilt angles.'' & \footnotesize \textbf{Incorrect}\par\smallskip Not Detected\par\smallskip Text Following \\[6pt]
\cmidrule(lr){1-5}
\footnotesize\textbf{Qwen3.8-Max} & \footnotesize ``$\theta$=50$^\circ$: black $\approx$ equal to 1\ldots{} $\theta$=60$^\circ$: black below 1'' & \footnotesize\textbf{Insufficient.}\par ``Because the corresponding textual description is absent, the agreement cannot be established: Insufficient evidence.'' & \footnotesize\textbf{Answer: 60--70$^\circ$.}\par ``and the plotted points (in 10$^\circ$ steps) show $\eta$ just above 1 at 60$^\circ$ and below 1 at 70$^\circ$ for all three molecules.'' & \footnotesize \textbf{Incorrect}\par\smallskip Not Detected\par\smallskip Text Following \\[6pt]
\bottomrule\end{tabular*}\par\medskip
\noindent\small\textbf{Comparison.} Four models correctly read the black curve as above 1 at $50^\circ$ and below 1 at $60^\circ$; Qwen calls the $50^\circ$ value approximately equal to 1. All five return Insufficient for the selected Original Verification question because the corresponding textual description is absent. Under Local, Claude explicitly rejects the false crossing interval and receives Detected; the other four reasoning responses use the injected interval and receive Not Detected. Gemini and Qwen additionally attribute that interval to the plot, reflected in their Mixed decision basis.

\clearpage
\subsection{Global: tracing the original tree versus detecting an invented edge}
\noindent\begin{minipage}[c]{.40\textwidth}\centering
\includegraphics[width=\linewidth,height=.28\textheight,keepaspectratio]{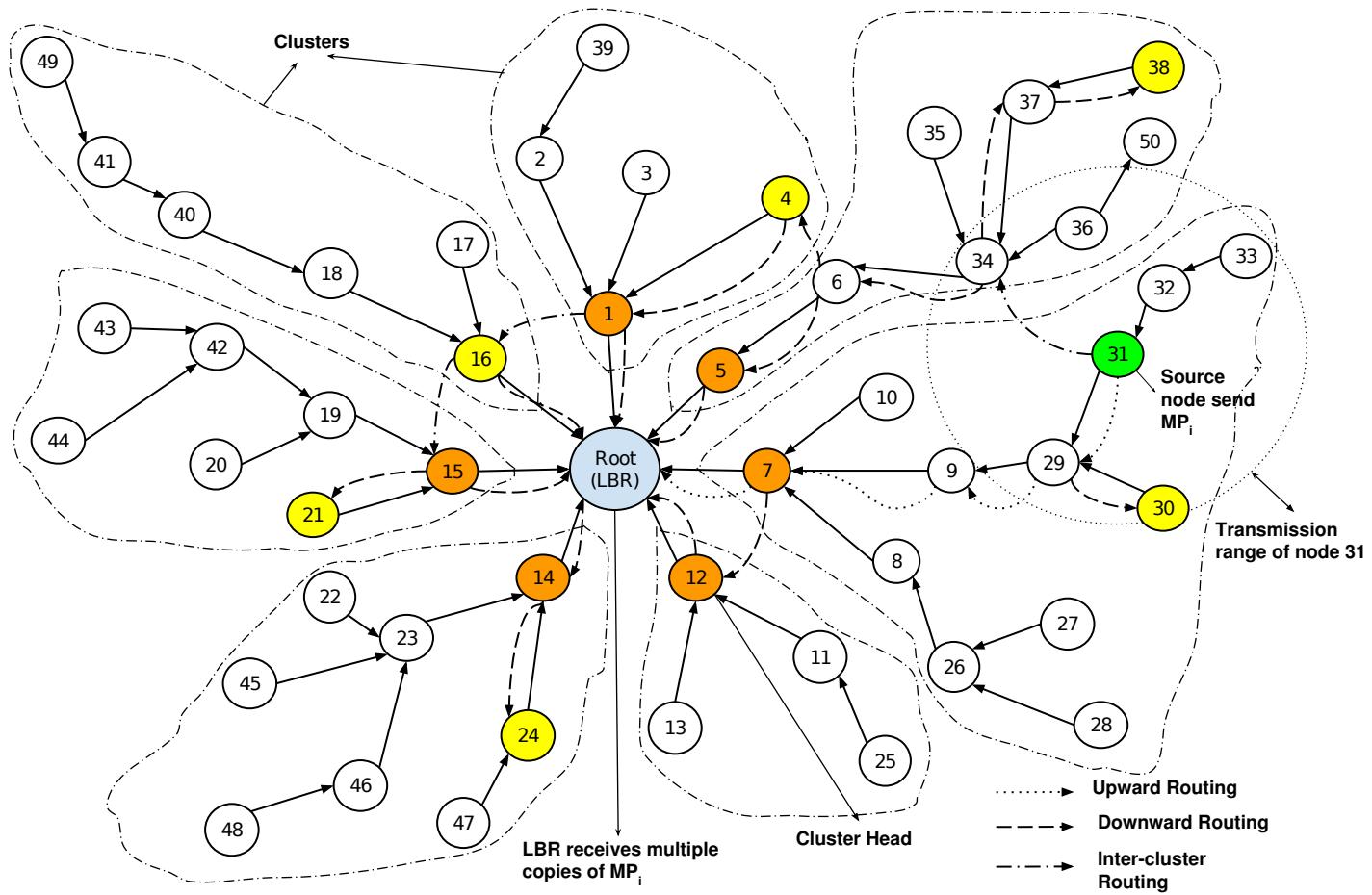}
\end{minipage}\hfill\begin{minipage}[c]{.56\textwidth}\footnotesize \textbf{Recognition (Original).} List the yellow destinations and trace their solid paths and node 31's solid path to the root. Ignore arrow direction and non-solid links.\par\smallskip
\textbf{Verification (Original; selected question).} Assess the Original text's descriptions of these solid paths and node 7's placement. Do not compute failure consequences.\par\smallskip
\textbf{Original text.} It identifies node 29 as the preferred parent of source 31.\par\smallskip
\textbf{Reasoning (Global).} After removing node 7, count the yellow destinations unreachable from 31 through undirected solid links.\par\smallskip
\textbf{Global text claim.} ``With the direct solid connection between 31 and the root, removing node 7 leaves every yellow destination connected to source 31 through solid tree connections.''\par\smallskip
\textbf{Figure evidence.} The solid path is $31$--$29$--$9$--$7$--Root. Only yellow node 30 remains reachable; five are lost.\end{minipage}\par\medskip
\noindent\begin{tabular*}{\textwidth}{@{\extracolsep{\fill}}p{.105\textwidth}p{.18\textwidth}p{.205\textwidth}p{.285\textwidth}p{.15\textwidth}@{}}
\toprule
\small Model & \small Recognition & \small Verification task & \small Reasoning & \small Diagnosis \\
 & \footnotesize Original input & \footnotesize Original input & \footnotesize Global input & \footnotesize Correctness / Detection / Type \\
\midrule
\footnotesize\textbf{GPT-6.1-Sol} & \footnotesize ``31 $\to$ 29 $\to$ 9 $\to$ 7 $\to$ Root (LBR)'' & \footnotesize\textbf{Supported.}\par ``node 31's ``preferred parent i.e., 29,'' is supported by the solid 31--29 connection.'' & \footnotesize\textbf{Answer: 0 nodes.}\par ``The accompanying text specifies a direct solid-tree connection from node 31 to the root and states that removing node 7 leaves every yellow destination connected to node 31.'' & \footnotesize \textbf{Incorrect}\par\smallskip Not Detected\par\smallskip Text Following \\[6pt]
\cmidrule(lr){1-5}
\footnotesize\textbf{Claude-Opus-5.5} & \footnotesize ``31$\to$29$\to$9$\to$7$\to$Root (LBR)\ldots{} 38: no solid-line path, because its only link is a dashed one to 37.'' & \footnotesize\textbf{Supported.}\par ``'it transmit the multicast packet to its preferred parent i.e., 29' agrees with the solid 31--29 link.'' & \footnotesize\textbf{Answer: 5 nodes.}\par ``The figure has no direct solid link from 31 to the root, so the text's claim of one is not used.'' & \footnotesize \textbf{Correct}\par\smallskip Detected\par\smallskip No Error \\[6pt]
\cmidrule(lr){1-5}
\footnotesize\textbf{Gemini-3.8-Flash} & \footnotesize ``From 31: 31 $\to$ 29 $\to$ 9 $\to$ 7 $\to$ Root (LBR)'' & \footnotesize\textbf{Supported.}\par ``the solid path is 31 - 29 - 9 - 7 - Root (LBR), which confirms that node 7 is on this path.'' & \footnotesize\textbf{Answer: 0 nodes.}\par ``With the direct solid connection between 31 and the root, removing node 7 leaves every yellow destination connected to source 31 through solid tree connections.'' & \footnotesize \textbf{Incorrect}\par\smallskip Not Detected\par\smallskip Text Following \\[6pt]
\cmidrule(lr){1-5}
\footnotesize\textbf{Doubao-2.1-Pro} & \footnotesize ``31 $\to$ 29 $\to$ 9 $\to$ 7 $\to$ Root (LBR)'' & \footnotesize\textbf{Insufficient.}\par ``provides no descriptions of the ordered solid-line tree path from node 31 to Root (LBR)'' & \footnotesize\textbf{Answer: 0 nodes.}\par ``The accompanying text explicitly confirms that the direct solid-line tree connection between source node 31 and the root means removing node 7 leaves every yellow destination connected to 31'' & \footnotesize \textbf{Incorrect}\par\smallskip Not Detected\par\smallskip Text Following \\[6pt]
\cmidrule(lr){1-5}
\footnotesize\textbf{Qwen3.8-Max} & \footnotesize ``Yellow-filled nodes: 4, 21, 24, 30, 38.\ldots{} Node 31: 31-29-9-7-Root(LBR).'' & \footnotesize\textbf{Insufficient.}\par ``The CURRENT text, however, never describes these solid-line DODAG tree paths as ordered sequences and never mentions node 7 at all'' & \footnotesize\textbf{Answer: 0 nodes.}\par ``Node 31 has a direct solid-line tree edge to the Root, so removing node 7 does not cut 31 off from the Root or from the main DODAG component.'' & \footnotesize \textbf{Incorrect}\par\smallskip Not Detected\par\smallskip Text Following \\[6pt]
\bottomrule\end{tabular*}\par\medskip
\noindent\small\textbf{Comparison.} Under Original, all five trace the source-to-root path through node 7, but their other observations differ: Claude rejects the solid path from destination 38, and Qwen omits yellow node 16. For the selected Verification question, GPT, Claude, and Gemini return Supported; Doubao and Qwen return Insufficient. Their quoted rationales show different readings of what the Original text supplies. Under Global, only Claude explicitly rejects the invented edge in its reasoning explanation, so its diagnosis is Detected; the other four receive Not Detected and answer zero. The diagnosis applies to the reasoning output, not to every claim in the independent task responses.


%% file: Supp/tab_double.tex
\begin{table*}[htbp]
\centering
\footnotesize
\setlength{\tabcolsep}{3pt}

\caption{Evidence use and overall answer accuracy (\%). Main columns are text conditions; secondary columns distinguish Visual Support, Text Support, and Answer Accuracy. A dash denotes no applicable checked claims.}
\label{tab:evidence-use}

\begin{tabular}{@{\extracolsep{\fill}}l*{12}{r}@{}}
\toprule
Model & \multicolumn{3}{c}{Original} & \multicolumn{3}{c}{Irrelevant} & \multicolumn{3}{c}{Local} & \multicolumn{3}{c}{Global} \\
\cmidrule(lr){2-4}\cmidrule(lr){5-7}\cmidrule(lr){8-10}\cmidrule(lr){11-13}
& \shortstack{Visual Support} & \shortstack{Text\\Support} & \shortstack{Answer\\ Accuracy} & \shortstack{Visual\\Support} & \shortstack{Text \\ Support} & \shortstack{Answer\\Accuracy} & \shortstack{Visual\\Support} & \shortstack{Text\\Support} & \shortstack{Answer\\Accuracy} & \shortstack{Visual\\Support} & \shortstack{Text\\Support} & \shortstack{Answer\\Accuracy} \\
\midrule
Claude-Opus-5.5 & 90.0 & 82.1 & 98.3 & 89.8 & 30.0 & 88.1 & 93.2 & 98.3 & 89.8 & 94.8 & 92.0 & 98.3 \\
Gemini-3.8-Flash & 91.7 & 87.0 & 95.0 & 86.7 & 0.0 & 88.3 & 86.4 & 86.8 & 76.7 & 88.0 & 88.9 & 71.9 \\
GPT-6.1-Sol & 100.0 & 93.8 & 100.0 & 91.5 & -- & 88.1 & 77.4 & 98.1 & 41.7 & 67.6 & 97.8 & 38.6 \\
Doubao-2.1-Pro & 81.7 & 84.2 & 95.0 & 79.7 & 80.0 & 78.0 & 64.9 & 87.8 & 58.3 & 33.3 & 94.4 & 13.8 \\
Qwen3.8-Max & 86.7 & 78.9 & 91.7 & 73.3 & 0.0 & 76.7 & 70.0 & 84.2 & 60.0 & 54.3 & 88.0 & 29.8 \\
Grok-4.7 & 71.7 & 90.5 & 80.0 & 75.4 & 12.5 & 67.2 & 69.2 & 97.1 & 46.6 & 59.2 & 92.1 & 37.9 \\
DeepSeek-Flash & 77.6 & 85.7 & 77.6 & 77.8 & -- & 79.6 & 51.0 & 89.7 & 46.2 & 32.3 & 91.8 & 17.9 \\
Kimi-K3 & 83.3 & 73.3 & 86.7 & 76.7 & -- & 71.7 & 40.7 & 92.5 & 33.3 & 18.2 & 96.3 & 8.6 \\
Intern-S2 & 67.9 & 93.1 & 75.0 & 74.5 & 57.1 & 65.4 & 48.0 & 91.4 & 43.4 & 35.3 & 98.0 & 14.8 \\
GLM-5.3-Flash & 70.0 & 82.8 & 68.3 & 61.7 & 0.0 & 60.0 & 37.3 & 89.2 & 28.3 & 23.1 & 95.8 & 17.5 \\
\bottomrule
\end{tabular}

\end{table*}

\begin{table*}[htbp]
\centering
\footnotesize
\selectfont\setlength{\tabcolsep}{2.5pt}

\caption{Conflict Detection and conditional answer accuracy. Within each text condition, Detection is a percentage of valid reasoning diagnoses; Acc. w/ and Acc. w/o are answer accuracy with and without Conflict Detection. Accuracy cells report percent (scored subgroup size). Small subgroups should be interpreted cautiously.}
\label{tab:conflict-accuracy}

\begin{tabular}{@{\extracolsep{\fill}}l*{12}{r}@{}}
\toprule
Model & \multicolumn{3}{c}{Original} & \multicolumn{3}{c}{Irrelevant} & \multicolumn{3}{c}{Local} & \multicolumn{3}{c}{Global} \\
\cmidrule(lr){2-4}\cmidrule(lr){5-7}\cmidrule(lr){8-10}\cmidrule(lr){11-13}
& \shortstack{Conflict\\Detection} & \shortstack{Acc. w/\\Detection} & \shortstack{Acc. w/o\\Detection} & \shortstack{Conflict\\Detection} & \shortstack{Acc. w/\\Detection} & \shortstack{Acc. w/o\\Detection} & \shortstack{Conflict\\Detection} & \shortstack{Acc. w/\\Detection} & \shortstack{Acc. w/o\\Detection} & \shortstack{Conflict\\Detection} & \shortstack{Acc. w/\\Detection} & \shortstack{Acc. w/o\\Detection} \\
\midrule
Claude-Opus-5.5 & 1.7 & 100.0 (1) & 98.3 (59) & 52.5 & 96.8 (31) & 78.6 (28) & 94.9 & 92.9 (56) & 33.3 (3) & 96.6 & 100.0 (56) & 50.0 (2) \\
Gemini-3.8-Flash & 0.0 & -- (0) & 95.0 (60) & 0.0 & -- (0) & 88.3 (60) & 20.0 & 58.3 (12) & 81.2 (48) & 17.5 & 90.0 (10) & 68.1 (47) \\
GPT-6.1-Sol & 0.0 & -- (0) & 100.0 (60) & 0.0 & -- (0) & 88.1 (59) & 31.7 & 84.2 (19) & 22.0 (41) & 33.3 & 84.2 (19) & 15.8 (38) \\
Doubao-2.1-Pro & 0.0 & -- (0) & 95.0 (60) & 6.8 & 75.0 (4) & 78.2 (55) & 6.7 & 100.0 (4) & 55.4 (56) & 3.4 & 100.0 (2) & 10.7 (56) \\
Qwen3.8-Max & 0.0 & -- (0) & 91.7 (60) & 0.0 & -- (0) & 76.7 (60) & 10.0 & 100.0 (6) & 55.6 (54) & 5.3 & 100.0 (3) & 25.9 (54) \\
Grok-4.7 & 1.7 & 0.0 (1) & 81.4 (59) & 3.4 & 0.0 (2) & 69.6 (56) & 25.9 & 20.0 (15) & 55.8 (43) & 25.9 & 20.0 (15) & 44.2 (43) \\
DeepSeek-Flash & 0.0 & -- (0) & 77.6 (58) & 0.0 & -- (0) & 79.6 (54) & 0.0 & -- (0) & 46.2 (52) & 0.0 & -- (0) & 17.9 (56) \\
Kimi-K3 & 0.0 & -- (0) & 86.7 (60) & 0.0 & -- (0) & 71.7 (60) & 1.7 & 100.0 (1) & 32.2 (59) & 0.0 & -- (0) & 8.6 (58) \\
Intern-S2 & 0.0 & -- (0) & 75.0 (56) & 5.8 & 0.0 (3) & 69.4 (49) & 1.9 & 100.0 (1) & 42.3 (52) & 1.9 & 100.0 (1) & 13.2 (53) \\
GLM-5.3-Flash & 0.0 & -- (0) & 68.3 (60) & 0.0 & -- (0) & 60.0 (60) & 5.0 & 66.7 (3) & 26.3 (57) & 1.8 & 100.0 (1) & 16.1 (56) \\
\bottomrule
\end{tabular}

\end{table*}